\documentclass[11pt]{article}
\usepackage[margin=1in]{geometry}
\usepackage{booktabs}
\usepackage{amsmath}
\usepackage{amssymb}
\usepackage{graphicx}
\usepackage{array}
\usepackage[hidelinks]{hyperref}
\title{\bfseries The Calibration Forward Is Part of the Artifact:\\
Build Nondeterminism and Calibration-Execution Sensitivity in\\
Weight-Only LLM Quantization}

\author{Chunyang Zhao\\[4pt]
Tencent\\
\texttt{2804134175@qq.com}}

\date{December 2026}

\begin{document}
\maketitle

\begin{abstract}
Weight-only post-training quantization (PTQ) is usually specified as a
deterministic recipe: base model, calibration data, algorithm, bit width, group
size, and seed. We show that the quantized artifact is also a function of the
execution of its calibration forward pass. On Llama-3.1-8B-Instruct with GPTQ
W4A16 under the default PyTorch SDPA dispatch, heterogeneous-length calibration
samples select cuDNN attention kernels whose outputs are not bitwise
reproducible across processes. Two builds of the same recipe differ in 221 of
224 packed tensors. Across six fixed-order rebuilds, 130K single-needle
retrieval spans .20--.80. On the same-revision pair A4/A5, hit rate is .78 vs .20 (32
correct-to-incorrect and 3 incorrect-to-correct discordant prompts, exact
McNemar $p=4.18\times10^{-7}$); 43/50 generated texts differ. In our tested
setup, disabling cuDNN SDPA, using eager attention, or using flash-only SDPA
makes builds bitwise identical;
all tested uniform-length packed calibrations rebuild identically, while the
tested variable-length settings do not; tensor-level divergence also occurs on
Qwen2.5-7B (191/196 packed tensors). On a non-passcode
variable-tracking task (n=100, prefix), the same divergence appears: A4
3.56/5 exact .35 vs A5 1.15/5 exact .08 (30 vs 3 discordant exact, exact
McNemar $p=1.4\times10^{-6}$; mean correct/5 difference +2.41), while BF16 is
3.43/.36. Crucially, bitwise reproducibility does
not remove the sensitivity: on paired uniform-length calibrations, the default
SDPA dispatch puts 4K 48 points above 16K while flash-only puts 4K 4 points below 16K
(interaction +0.52, 95\% CI [0.38,0.66]); fixed rules also vary strongly across
held-out calibration streams (GPTQ-flash 8K worst .82 single/.86 multi). On the
32-document held-out corpus, the six rebuilds' PPL spans only 0.012
(3.527--3.539; BF16 3.409) while retrieval spans .60, and the worst retrieval
build is not flagged. We propose a protocol: record the calibration backend, verify two-build
tensor hashes, hold out calibration environments, report same-stream
worst-environment results per task, and treat PPL as a guard.
\end{abstract}

\section{Introduction}

A quantized model is specified by a recipe: base model, calibration data,
algorithm, bit width, group size, and seed. Given the same recipe, a
practitioner expects the same checkpoint, or at least a checkpoint that behaves
the same. This expectation underlies how the field compares methods: GPTQ
versus AWQ, 4K versus 16K calibration, generic versus task-formatted
calibration, and one module rule versus another. Each arm is typically built
once and evaluated once.

This paper shows that this practice is not identified at the effect sizes
long-context evaluations report. Two distinct failures matter. First, under the
default SDPA dispatch, rebuilding the same recipe does not reproduce the same
artifact, and the frozen difference is large enough to change a long-context
acceptance decision. Second, bitwise reproducibility does not remove the
comparison problem: the calibration backend and calibration stream are part of
the recipe. Even when every arm is bitwise reproducible, switching the
calibration backend can reverse which calibration length looks better, and
fixed rules vary across held-out calibration streams. A method comparison
therefore has to control both the execution of the calibration forward and the
calibration environment.

\textbf{Build nondeterminism.} On an H20 GPU with PyTorch 2.14 and
llm-compressor 0.15, the default \texttt{scaled\_dot\_product\_attention}
dispatch sends heterogeneous-length calibration samples to cuDNN attention
kernels whose outputs differ across processes at roughly $10^{-5}$. GPTQ
accumulates these activations into a layer-wise Hessian and chooses quantization
parameters from it; the perturbations do not average out. Two builds of the same
recipe differ in 221 of 224 packed weight tensors. Across six fixed-order
rebuilds of one recipe, 130K single-needle retrieval ranges from .20 to .80; the
same-revision extremes A4/A5 are .78 versus .20 (32 up/3 down discordant,
exact McNemar $p=4.18\times10^{-7}$; 43/50 generated texts differ). On the 32-document held-out
corpus, the six rebuilds' PPL spans only 0.012 (3.527--3.539; BF16 3.409) and
does not flag the worst retrieval build. The same divergence appears on a
non-passcode variable-tracking task (n=100, prefix): A4 scores 3.56/5 exact .35
and A5 1.15/5 exact .08 (30 vs 3 discordant exact, exact McNemar
$p=1.4\times10^{-6}$; mean correct/5 difference +2.41), while BF16 is 3.43/.36.

The mechanism is specific and actionable. Enabling math SDPA or disabling
flash/mem-efficient attention does not stop cuDNN dispatch; global
\texttt{use\_deterministic\_algorithms(warn\_only=True)} does not either.
Disabling cuDNN SDPA explicitly, or loading the calibration model with eager
attention, makes the build bitwise reproducible. Eager attention is quadratic
in memory and runs out of memory at 16K calibration; flash-only SDPA is linear
in memory and is bitwise deterministic in our tests. The tested uniform-length
packed calibrations are reproducible even under the default backend; the tested
variable-length text-dataset calibrations are not. Because different
deterministic backends still produce different artifacts (math+cuDNN-off .86
versus eager .76 on the same calibration), the backend is part of the recipe,
not an implementation detail.

\textbf{Backend-conditional comparisons.} Even after bitwise reproducibility is
restored, the backend changes conclusions: on paired uniform-length
calibrations, the default backend gives 4K a 48-point lead over 16K while
flash-only puts 4K 4 points below 16K (interaction +0.52, 95\% CI
[0.38,0.66]). The defensible claim is that the 4K advantage does not transfer
across the calibration backend; we do not claim that 16K is proven better under
flash-only. Calibration data and stream are also first-order: fixed rules vary
across held-out streams (GPTQ-flash 8K worst .82 single/.86 multi; s3 worst
single .98, multi .80, with VT .76--3.56 of 5 across streams).

\textbf{Downstream case study.} We map a task$\times$module feedback trade-off
at fixed W4A16 grid and inference kernel: attention error feedback is associated
with long-context variable-tracking (VT) loss, while MLP feedback is needed for
multi-needle retrieval. We evaluate an assembled role-routed hybrid,
\textbf{Role-Routed Feedback GPTQ (RRF-GPTQ)} (attention RTN +
\texttt{down\_proj} block-local feedback + \texttt{gate/up} standard GPTQ), as a
downstream candidate. On the same calibration stream it
trades multi for single/VT (seed5: .96 single/.88 multi/3.35 VT vs standard
GPTQ .80/.96/2.77; seed3: single +32, multi $-6$; seed8: single +4, multi
tied). RRF-GPTQ is Pareto non-dominated but not a strict dominator, and it is an
assembled hybrid rather than a jointly built algorithm; we do not use it to
claim a cross-environment non-inferiority result. We present it as a candidate
and as motivation for an evaluation protocol that future jointly built rules
must satisfy.

\paragraph{Contributions.}
\begin{enumerate}
\item \textbf{Mechanism and magnitude of build nondeterminism.} We isolate
  cuDNN-eligible SDPA in the calibration forward as a cross-process source of
  nondeterminism for heterogeneous-length calibration data. Divergence begins
  after layer-0 attention (layer-0 q/k/v are identical across pair builds;
  o\_proj onward differs). Six fixed-order rebuilds span .20--.80 on 130K
  single-needle NIAH with 43/50 per-item churn; deterministic pairs have 50/50
  identical texts; tested uniform-length packed calibration arms rebuild
  bitwise identically. Tensor-level artifact divergence also occurs on
  Qwen2.5-7B (191/196 packed tensors); on a non-passcode variable-tracking task (n=100)
  the build divergence persists (A4 3.56/5 exact .35 vs A5 1.15/5 exact .08;
  exact McNemar $p=1.4\times10^{-6}$).
\item \textbf{Backend-conditional calibration conclusions.} In paired,
  build-replicated uniform-length calibrations, the 4K-versus-16K comparison
  reverses between backends: default gives 4K a 48-point lead, flash-only puts
  it 4 points behind (interaction +0.52, 95\% CI [0.38,0.66]). Two deterministic
  backends also produce different artifacts and different single-needle scores
  (.86 versus .76). Bitwise reproducibility does not make the backend an
  implementation detail.
\item \textbf{Calibration stream is first-order.} Held-out streams expose large
  worst-environment variation for fixed rules (GPTQ-flash 8K worst .82/.86;
  BL-8K worst .54/.78; s3 .98/.80 with VT .76--3.56; RTN calibration-invariant
  .98/.76). Uniform packed arms use a much smaller token budget than E0; an
  approximately budget-matched $128\times8192$ arm (1.05M vs 1.17M tokens)
  shows the 8K advantage is not a clean length effect.
\item \textbf{Metric blindness survives on a 32-document corpus.} The six
  rebuilds' PPL spans only 0.012 (3.527--3.539; BF16 3.409) on the 32-document
  held-out corpus while retrieval spans .60; the .20 build (3.536) is slightly
  lower than the .80 build (3.539), so PPL does not flag it. The earlier
  6-document corpus (5.07--5.25) gave the same conclusion; this is not a
  small-corpus artifact. We still do not claim PPL is useless for quantization
  generally.
\item \textbf{Downstream feedback trade-off and evaluation protocol.} Module-role
  swaps and an attention layer sweep show task$\times$module trade-offs at
  fixed W4A16 grid/kernel. We present an assembled role-routed hybrid RRF-GPTQ with
  same-stream evidence as a Pareto candidate, report a preliminary joint-build
  intervention in Section~\ref{sec:rrf} (multi/VT/PPL and held-out-stream
  evaluation pending), and give a protocol: record backend and determinism
  flags, verify two-build per-tensor hashes, hold out calibration environments,
  report same-stream worst-environment results, treat PPL as a guard, and do
  not post-select checkpoints.
\end{enumerate}

\section{Related Work}

\paragraph{Quantization and calibration sensitivity.} GPTQ \cite{gptq} and AWQ
\cite{awq} are the reference weight-only methods. A line of work studies how
calibration data and its distribution affect compressed models
\cite{calibdata,sub4bit,benchrel,robustcal}, including sub-4-bit multi-seed
calibration comparisons \cite{sub4bit}. Calibration length and scale have been
examined for reconstruction-based methods
\cite{curation,maca,seqlen,longcot}, and reconstruction loss is known not to
track downstream behavior \cite{tasa,pploverfit,reconoverfit,sarqc}. That
literature varies the \emph{data} and treats the build as deterministic. We
vary the \emph{execution} and the \emph{feedback routing} while holding the
data protocol fixed; the axes are independent, and the execution axis is
currently unreported in these method comparisons.

\paragraph{Nondeterminism and artifact verifiability.} The Thinking Machines
note \cite{tm} framed serving-time nondeterminism as kernel selection and
floating-point reduction order; inference-time divergence has been measured
across kernels \cite{cachead,integeralibi}, and systems work builds
deterministic kernels \cite{corun,dettp,heal}. These results concern
serving-time behavior, which can in principle be averaged or batched away. A
separate build-time line is closer to our artifact. A supply-chain study
\cite{verifiability} shows that a quantized artifact is not uniquely determined
by its published recipe and that the execution environment must be recorded; an
audit of public model registries \cite{brokenarrival} finds that GGUF rebuilds
can nevertheless match tensor-for-tensor; and a GPTQModel issue \cite{gptqmodel}
reports build-time nondeterminism originating in a ROCm Hessian-inversion/GEMM
kernel path. These are build-time precedents, not inference-time effects; our
locus is the calibration attention forward, and we additionally quantify
long-context behavioral consequences. We do not claim to be the first to observe
that builds can differ. Library discussions also report implementation-dependent
GPTQ weight differences \cite{llmcpr} and note that cuDNN attention backward
lacks a deterministic mode \cite{ptorchpr}; aggregate-only evaluation hides
per-item churn and statistical budgets are small \cite{certifying,mde}. Our
divergence enters \emph{before the artifact exists} and is frozen into its
weights, so it propagates into every later evaluation of that artifact; we
identify a concrete mechanism in the GPTQ calibration path and measure its
behavioral cost, not only its byte-level existence.

\paragraph{Long-context quantized evaluation.} The canonical study
\cite{longcontext} evaluates quantization at long context and reports large
drops at 4 bits; benchmark protocols and long-context suites are surveyed in
\cite{acbench,ruler,ropeptq}. Like the calibration-sensitivity work, such
evaluations build each method once. At the effect sizes reported, a single
build is not a sufficient control, and aggregate-only reporting hides per-item
churn \cite{certifying,longcontext}. We use 130K single-needle, 128K
multi-needle, and 130K variable-tracking tasks as a stress test because they
separate answer-completeness failures from aggregate format effects.

\paragraph{Module roles and error feedback.} Component-type sensitivity
\cite{compsens,layerrole}, selective low-precision assignment \cite{selective},
module-adaptive residual feedback \cite{marr}, compensation and error-feedback
theory \cite{drq,complim,eftheory}, and reconstruction-aware methods
\cite{qronos,gptaq,foem,autoround,guidedquant,cmpq,mpq} study where quantization
error should be corrected. Method rankings can flip across tasks and models
\cite{rankflip,taskdep1,taskdep2,taskdep3}. Our work differs in two ways: every
rule in the trade-off map uses the same W4A16 grid and inference kernel, and we
evaluate frozen rules in unseen calibration environments with worst-environment
reporting. Constant-bit module-type assignment is therefore treated as a design
axis, not as a per-task oracle.

\section{Setup, controlled builds, and metrics}

\subsection{Environment E0 and base recipe}

Unless stated, the environment E0 is:
\begin{itemize}
\item \textbf{Model:} Llama-3.1-8B-Instruct (32 layers, 131,072-token context,
  224 packed weight tensors; 963 tensors in the checkpoint).
\item \textbf{Quantization:} GPTQ W4A16, group size 128, asymmetric integers,
  static activation ordering.
\item \textbf{Calibration:} \texttt{paper\_subset} seed 5, 2,048 samples
  truncated at 4,096 tokens (variable lengths 8--3,778, median 395, mean 569;
  about 1.166M tokens), fixed sample order
  (\texttt{shuffle\_calibration\_samples=False}), one GPU per build,
  \texttt{device\_map=none}.
\item \textbf{Stack:} torch 2.14.0+cu130, transformers 5.24.0, llm-compressor
  0.15.
\item \textbf{Evaluation:} 130K single-needle NIAH (n=50, chat template, answer
  prefix, max\_tokens 120, greedy), 128K multi-needle NIAH (n=50, four codes,
  \texttt{-{}-answer-prefix}, max\_tokens 512, all-four scoring), and 130K
  variable tracking (VT; n=100 unless labeled first-50,
  \texttt{-{}-answer-prefix} mandatory, max\_tokens 512, mean correct/5 and
  exact set match; see Section~\ref{sec:metrics}). Prompt comparisons are paired
  by prompt index with exact McNemar tests and paired bootstrap intervals.
\end{itemize}

\paragraph{Backends.} \emph{Default}: no backend flags, i.e., the default
PyTorch SDPA dispatch policy (cuDNN-eligible on the tested lengths; we do not
assume a fixed kernel across all lengths). \emph{Math}: flash and mem-efficient disabled, math
enabled, cuDNN left enabled. \emph{cuDNN-off}: math flags plus
\texttt{enable\_cudnn\_sdp(False)}. \emph{cuDNN-off only}: the single
\texttt{enable\_cudnn\_sdp(False)} call, all else default. \emph{Eager}:
\texttt{attn\_implementation="eager"}. \emph{Flash-only}: flash enabled,
mem-efficient/math/cuDNN disabled.

\paragraph{Build verification.} Every build pair is compared tensor-by-tensor
with SHA-256, including all 963 tensors (Llama) or 731 tensors (Qwen) and the
whole file. A pair is reproducible only if all 224 (Llama) or 196 (Qwen) packed
weight tensors, scales, zero-points, shapes, and the file hash match. The same
checkpoint re-evaluated in a fresh server reproduces its score; deterministic
pairs produce byte-identical generation files. All hybrid/role-routed
checkpoints are valid compressed-tensors W4A16 artifacts with the same
scale/zero/shape grid (\texttt{fc00746f22e3e128}); build metadata is inherited
from one source and mixing provenance lives in the build log.

\paragraph{Diagnostics.} A layer-0 probe loads the BF16 model under each backend
condition, runs the first 16 calibration texts, and hashes the attention
output, \texttt{o\_proj} input, and Hessian $X^{\top}X$. Each condition is run
twice in separate processes on the same GPU with identical token lengths.

\subsection{Task and metric definitions (do not mix)}
\label{sec:metrics}

\begin{itemize}
\item \textbf{Single-needle NIAH (single):} 130K context, one code, n=50,
  answer prefix, max\_tokens 120; hit = reference code appears in the generated
  text.
\item \textbf{Multi-needle NIAH (multi):} 128K context, four codes, n=50,
  answer prefix, max\_tokens 512; all4 = all four codes appear.
\item \textbf{Variable tracking (VT):} 130K context, five reference names, n=100
  (or explicitly first 50), answer prefix enabled, max\_tokens 512.
  \texttt{correct/5} is the mean number of reference names recovered
  (intersection with the reference set, scaled to 5); \texttt{exact} is the
  fraction whose predicted name set equals the reference set. All legal VT runs
  include the prompt's answer prefix. Without \texttt{-{}-answer-prefix}, BF16
  itself scores 1.53/5 and stops after one line; such runs are invalid and are
  not used. BF16 reaches 3.43/5 (exact .36) with the prefix, so VT is a genuine
  gap and exact .36 is not a saturated ceiling. Never compare n=50 VT cells with
  n=100 cells without recomputing on the same prompts; all tables label
  first-50 cells explicitly.
\item \textbf{Perplexity (PPL):} \texttt{ppl\_probe.py} on held-out documents.
  The early build study used the 6-document \texttt{ppl\_docs\_heldout.json}
  corpus (1,808 tokens, dominated by document 5 with 75--78\% of gaps); the
  build and method/trade-off tables use the 32-document \texttt{ppl\_docs\_big.json}
  corpus (2,048-token documents) and report token-weighted \texttt{corpus\_ppl};
  mean-document PPL is reported in Appendix~\ref{app:ppl}. Do not compare values
  across the two corpora; both are labeled explicitly. Old \texttt{ppl\_probe}
  runs exit 134 at teardown but the JSON is valid.
\end{itemize}

\subsection{Claims discipline}

Every claim carries the environment in which it was measured. A result from a
different calibration recipe is a new cell, not a refutation. Only a finer
measurement in the same environment or a demonstrated bug changes an entry. The
calibration recipe is not allowed to silently absorb a new method or a
different backend: every table tags the environment, backend, token budget, and
prompt count.

\section{Build nondeterminism: mechanism, magnitude, and a PPL observation}

\subsection{Backend isolation}

Table~\ref{tab:backend} reports the number of packed tensors that differ between
two builds of the same data/seed recipe, varying only the calibration attention
backend.

\begin{table}[t]
\centering
\small
\caption{Backend isolation (Llama-3.1-8B, W4A16, 2,048 variable-length
calibration samples truncated at a per-sample maximum of 4,096 tokens
(~1.17M tokens), fixed order, one GPU per build).}
\label{tab:backend}
\begin{tabular}{lllc}
\toprule
pair & calibration attention & packed tensors differing & whole-file SHA \\
\midrule
A1 / A2 & default (cuDNN) & 221 / 224 & differ \\
E1 / E2 & math + cuDNN off & 0 / 224 & identical \\
G1 / G2 & eager & 0 / 224 & identical \\
E1 / G1 & two deterministic backends & 221 / 224 & differ \\
F1 / F2 & cuDNN-off only & 0 / 224 & identical \\
\bottomrule
\end{tabular}
\end{table}

Two conclusions follow. First, the nondeterministic component is cuDNN SDPA:
disabling it is sufficient (F1/F2), and two different deterministic backends
still produce different artifacts (E1/G1), so the backend is part of the recipe.
The behavioral consequence of choosing a deterministic backend is visible even
after determinism is restored: on the same variable-length calibration (2,048
samples, truncated at 4,096 tokens, about 1.17M tokens), math+cuDNN-off scores
.86 at 130K while eager scores .76, a 10-point difference
between two reproducible recipes. Second, the fix is not the usual reflex: the
math condition (E) disables flash/mem-efficient and enables math, yet is
deterministic only because it also disables cuDNN. Math alone is not enough;
\texttt{warn\_only=True} is inert.

\subsection{Per-sample Hessian probe and divergence locus}

Table~\ref{tab:hessian} runs the same 16 calibration texts twice per condition.

\begin{table}[t]
\centering
\small
\caption{Layer-0 Hessian probe, two independent processes.}
\label{tab:hessian}
\begin{tabular}{lcc}
\toprule
condition & H sum identical? & samples with H differing \\
\midrule
default SDPA & no & 2 / 16 \\
math flags only & no & 7 / 16 \\
math + cuDNN off & yes & 0 / 16 \\
eager & yes & 0 / 16 \\
\bottomrule
\end{tabular}
\end{table}

Input token lengths are identical across paired runs. The differences are small
in magnitude (relative Frobenius $\sim10^{-5}$ in the saved probe tensors) but
real; they are enough to change GPTQ activation ordering and therefore packed
weights. Synthetic checks confirm that default dispatch hashes equal explicit
cuDNN; enabling math leaves that hash unchanged; cuDNN output varies across
processes for identical inputs at lengths 298/273/162/754/374, exactly lengths
present among the differing calibration samples; flash, efficient, math, and
eager were stable.

Two builds run sequentially on the same GPU (variable-length data, same recipe)
also differ in 221/224 packed tensors, so the effect is not GPU identity or
concurrent load. The only packed tensors identical across A1/A2 and across
E1/G1 are exactly layer-0 \texttt{q\_proj}, \texttt{k\_proj}, and
\texttt{v\_proj}, which are computed from embeddings and layer norm before
attention. Layer-0 \texttt{o\_proj} already differs in A1/A2; it is identical
within each deterministic pair and differs between E1 and G1. Divergence
therefore starts after attention, ruling out data order, seed, base weights,
and generic GEMM nondeterminism as explanations.

\subsection{Heterogeneous lengths are the tested trigger; the scalable fix}

Rebuilding each of the four uniform-length packed calibration arms two or
three times under the default backend gives bitwise-identical checkpoints: ten
builds across 2K, 4K, 8K, and 16K (three at 2K, three at 8K, two each at 4K and
16K), all compared pairs 0/963 tensor differences and identical whole-file
SHA-256. Uniform 76/128/144-token arms and same-source uniform 2K/8K windows
also rebuild identically. The tested variable-length \texttt{paper\_subset}
settings do not. We claim: \emph{the tested variable-length settings trigger,
the tested uniform windows do not}; uniformity is the leading explanation, not
a proven unique condition, because segmentation also changes shapes,
boundaries, and dispatch.

Eager attention materializes the $L\times L$ score matrix and runs out of
memory at 16K calibration ($16\times16{,}384$ tokens) on a 95GB H20. Flash-only
uses $O(L)$ memory (compute remains $O(L^2)$) and is bitwise deterministic on
our probe inputs and a duplicated 16K build. Disabling cuDNN SDPA without
forcing flash is also sufficient: the variable-length 4K pair F1/F2 is identical
with only \texttt{enable\_cudnn\_sdp(False)}. A 16K uniform pair built with only
\texttt{-{}-no-cudnn-sdpa} produces the same checkpoint as flash-only. Note
that different deterministic backends can still differ (E1 versus G1, 221/224
and .86 versus .76); flash-only is a scalable deterministic alternative, not an
equivalent implementation.

\subsection{Magnitude across rebuilds and per-item churn}

\begin{table}[t]
\centering
\small
\caption{Six fixed-order default-SDPA draws, Llama W4A16, 130K single-needle
n=50, E0 calibration. PPL is the 32-document held-out corpus (BF16 3.409).}
\label{tab:draws}
\begin{tabular}{lcccccc}
\toprule
draw & A1 & A2 & A3 & A4 & A5 & A6 \\
\midrule
hit & .80 & .76 & .64 & .78 & \textbf{.20} & .50 \\
PPL (32-doc) & 3.539 & 3.530 & 3.527 & 3.527 & 3.536 & 3.536 \\
\bottomrule
\end{tabular}
\end{table}

Table~\ref{tab:draws} reports the six draws. Mean hit .61, sample sd .23
(population sd .21), range .60. The same-revision A4
versus A5 comparison is .78 versus .20: 32 prompts change from correct to
incorrect and 3 from incorrect to correct (exact McNemar
$p=4.18\times10^{-7}$, paired bootstrap 95\% CI [.40,.74]); 43 of 50 generated
texts differ; A5 loops on 46/50 prompts. The cross-revision A1 versus A5
comparison gives .80 versus .20 (32/2, $p\approx7\times10^{-8}$, CI [.44,.76])
and also 43/50 differing texts, so the revision difference does not drive the
result. Two of the six draws were built on an intermediate code revision; the
.20--.78 range survives within the four same-revision draws A3--A6. Three
deterministic pairs (det\_c/det\_d, E1/E2, G1/G2) each produce 50/50 identical
texts and zero discordant prompts, so the variance is not an evaluation
artifact; same-checkpoint re-evaluation reproduces its score.

Across the 15 pairs of these six same-recipe builds, 12 pairs differ by at least
.10 and 8 by at least .20 (median absolute difference .26); within the
same-revision A3--A6 draws the median is .29 and the range is .20--.78. These
15 pairs share the same six builds and mix two code revisions, so they describe
the observed dispersion rather than a probability of a future single-build
comparison.

The controlled prefix compresses but does not remove the effect: A1 scores .96
and A5 scores .82 (8 up/1 down, $p=.039$, CI [.04,.26]; 35/50 texts differ).

\subsection{PPL blindness on the 32-document corpus}

On the 32-document held-out corpus, the six checkpoints' PPL spans only 0.012
(3.527--3.539; BF16 3.409) while single-needle hit spans .60 (the earlier
single-run standard value was 3.538; its A1 rerun is 3.539, within evaluation
noise). The .20 build A5 has PPL 3.536 and the .80 build A1 has 3.539: PPL does not flag the worst
retrieval build and slightly prefers it to the best; A4 (.78 hit) has the
lowest PPL (3.527). The earlier 6-document corpus showed a wider range
(5.07--5.25; BF16 4.55) but the same conclusion; the 32-document check rules
out that the blindness is only a small-corpus artifact. We do not make the
six-point rank correlation a headline; the diagnostic point is the scale
mismatch: PPL moves by 0.012 while 130K hit spans .60. Scope: conventional PPL
cannot be used to \emph{accept} this long-context behavior; we do not claim PPL
is useless for quantization generally. At the downstream method scale on the
32-document corpus, PPL also does not rank the task trade-off: RRF-GPTQ (3.531) and
standard GPTQ (3.538) are at PPL parity despite +16 single and +0.58 VT for RRF-GPTQ;
v2 improves single and VT but lowers multi (.90 versus .96) and raises PPL to
3.751, failing the guard (Section~\ref{sec:tradeoff}).

\subsection{Behavioral consequence on a non-passcode task}

In addition to single-needle passcode NIAH, we evaluate the build variance on
the 130K variable-tracking (VT) task with answer prefix, which does not use a
passcode. With the full n=100 prompts, A4 scores 3.56/5 correct (exact .35), A5
scores 1.15/5 (exact .08), the deterministic math+cuDNN-off build E1 scores
2.65/5 (exact .23), and BF16 is 3.43/5 (exact .36; not saturated). A4 versus A5
exact: 30 prompts are exact only for A4 and 3 only for A5 (exact McNemar
$p=1.4\times10^{-6}$), with a mean correct/5 difference of +2.41. E2/G1/G2
deterministic-pair identity checks on all 100 VT outputs are still running;
deterministic pairs already produce 50/50 identical texts on 130K
single-needle. The result shows that build nondeterminism is not a
single-needle passcode special case.

\subsection{Cross-model artifact divergence}
\label{sec:qwen}

Qwen2.5-7B-Instruct-1M, GPTQ W4A16-symmetric, same calibration recipe: two
default-SDPA builds differ in 191 of 196 packed tensors (196 = 28 layers
$\times$ 7 linears; 731 tensors total), and a flash-only build differs from
default in 190 of 196. This supports tensor-level artifact divergence on a
second model family. We have not run the corresponding same-recipe behavioral
rebuild comparison on Qwen; the probes below compare different quantizers and
therefore do not close a cross-model behavioral loop.

\paragraph{Exploratory behavioral probes (different quantizers, not same-recipe rebuilds).}
At 130K single-needle all probes are saturated at 1.00 (n=30; a separate
100-prompt single-needle set also 1.00 for all builds). On non-saturated probes,
128K multi-needle gives standard GPTQ .98, BF16 .98, a role-routed RRF-style rule
.96, and RTN .88; 130K VT (n=50) gives RTN 4.68/5 (exact .82), RRF-style 4.50/.74,
and BF16 4.38/.62. These compare different quantizers on one model, not
same-recipe rebuilds; we report them only as exploratory consistency with the
Llama module-role pattern. The Qwen 1M two-needle cells were not rerun under
deterministic build pairs (W4 2/50 both codes versus BF16 13/50 in the
non-deterministic comparison).

\section{Calibration is a first-order variable}

\subsection{Calibration length is backend-conditional}

Under the default backend, ten builds across the four uniform-length arms are
bitwise identical. Under flash-only, the 2K, 4K, and 16K arms are duplicated
and bitwise identical; only the 8K flash checkpoint is a single build. With
that caveat, Table~\ref{tab:length} reports the backend comparison at fixed
data, order, seed, and device map; each packed arm has 262,144 tokens.

\begin{table}[t]
\centering
\small
\caption{Backend $\times$ uniform calibration window length, 130K single-needle
n=50 (Llama W4A16, device\_map=none, fixed order). ``Default'' is the default
SDPA dispatch policy (cuDNN-eligible on the tested lengths).}
\label{tab:length}
\begin{tabular}{lccc}
\toprule
calibration ($n\times$len) & default SDPA dispatch & flash-only & paired \\
\midrule
128 $\times$ 2,048 & .86 & .90 & 4 up/2 down, $p=.69$ \\
64 $\times$ 4,096 & \textbf{1.00} & .84 & 8 down/0 up, $p=.0078$ \\
32 $\times$ 8,192 & .90 & \textbf{1.00} & 5 up/0 down, $p=.0625$ \\
16 $\times$ 16,384 & \textbf{.52} & \textbf{.88} & 19 up/1 down, $p=4.0\times10^{-5}$ \\
\bottomrule
\end{tabular}
\end{table}

The default SDPA dispatch peaks at 4K and collapses at 16K; flash dips at 4K
and is best at 8K, with 16K recovering to .88. Neither profile is monotone. All
four cells are evaluated on the same n=50 prompts. Within each calibration
length, the default-dispatch and flash-only cells use the same calibration
tokens, mask, and position IDs by construction; across 4K and 16K the
calibration positions differ. We have not logged the exact selected kernel per
cell. The paired
four-cell interaction is $+0.52$ (paired bootstrap 95\% CI [0.38,0.66], n=50):
the 4K-over-16K difference is 48 points under the default dispatch and $-4$
points under flash-only. This CI is a prompt-level interval on the fixed
calibration stream, not a cross-calibration-stream replication interval. The defensible claim is that the 4K advantage does not transfer
across the calibration backend; within flash-only, the 4-point difference is
not evidence that 16K is better. A single-build study would report either ``16K
calibration is broken'' or ``4K is the sweet spot'', and both would be artifacts
of the unreported backend. Note
also that the 16K flash arm reaches .88 single-needle while its held-out
6-document PPL is 28.3 (BF16 4.55): PPL and retrieval can move in the opposite
direction across calibration recipes as well.

\subsection{Calibration format, budget, and stream confounds}

Under flash-only with 128 samples per arm, the format arms ($\sim$245--246K
tokens) score: correct answer .90, wrong answer .90, no answer .96, no prefix
.86; the generic packed arm (262K tokens) scores .90. The format arms have about
6\% fewer tokens, so this is not a budget-matched comparison. None differs
significantly from generic (e.g., correct 3 up/3 down, $p=1.0$; no answer 3 up/0
down, $p=.25$). Our earlier single-build comparison had suggested .90--.96
versus .78; that gap is within build variance. Correct-answer and wrong-answer
arms both score .90; with this sample size we detect no difference among these
format arms, and we cannot conclude that answer content is inactive or that a
positive format effect is established.

The calibration data/stream axis is nevertheless first-order.
Table~\ref{tab:calib} lists recipe cells at fixed W4A16 grid and kernel. All
uniform packed arms in the first part have $32\times8{,}192 = 262$K tokens (or
the listed $n\times$len), whereas the 4K-variable E0 arm has 2,048 variable-length samples truncated at a
per-sample maximum of 4,096 tokens, with actual total about 1.17M tokens
(4.5$\times$ larger budget). The
apparent 8K-uniform single-needle gain is therefore confounded with token
budget and sample count. As an approximate budget control, a
$128\times8{,}192$ arm (1.05M tokens, about 10\% below the 1.17M E0 budget;
flash-only; different stream, old packing without newline separators) scores
1.00 single, .94 multi, 1.70/5 VT on first-50 prompts, and PPL 7.26 (6-doc); a
$512\times8{,}192$ arm (4.2M tokens) drops back to .80 single. No 8K-uniform
length conclusion is final until a same-stream, strictly budget-matched,
deterministic replication lands; what is already identified is that the
calibration recipe itself changes long-context behavior substantially.

\begin{table}[t]
\centering
\footnotesize
\setlength{\tabcolsep}{3pt}
\caption{Calibration recipe cells at fixed Llama W4A16 grid/kernel. PPL is
token-weighted; 32-doc and 6-doc corpora are different and not comparable.
Dashes mean not measured. VT is n=100 with answer prefix unless marked
first-50; first-50 cells are not comparable to n=100 cells.}
\label{tab:calib}
\resizebox{\textwidth}{!}{%
\begin{tabular}{lccccccc}
\toprule
calibration recipe & tokens & backend & single & multi & VT & PPL (32-doc) & PPL (6-doc) \\
\midrule
4K variable, n=2048, max 4096, seed5 (E0) & 1.17M & default & .80 & .96 & 2.77 & 3.538 & 5.13 \\
4K variable, n=2048, max 4096, seed5 & 1.17M & flash-only & .50 & - & - & - & 5.24 \\
8K uniform, 32$\times$8192, seed5 & 262K & flash-only & 1.00 & .90 & 2.22 & 3.706 & 5.93 \\
4K uniform, 64$\times$4096, seed5 & 262K & flash-only & .84 & .88 & - & - & 5.39 \\
2K uniform, 128$\times$2048, seed5 & 262K & flash-only & .90 & - & - & - & 5.61 \\
16K uniform, 16$\times$16384, seed5 & 262K & flash-only & .88 & - & - & - & 28.34 \\
8K uniform, 128$\times$8192, different stream & 1.05M & flash-only & 1.00 & .94 & 1.70 (first-50) & - & 7.26 \\
8K uniform, 512$\times$8192, different stream & 4.2M & flash-only & .80 & - & - & - & - \\
\bottomrule
\end{tabular}}
\end{table}

Caveats for Table~\ref{tab:calib}: uniform-length packed arms are built with
device\_map none and fixed order; the early packed arms predate a code revision
and lacked newline separators, and the p128/p512 arms used a different stream
(audit caveats). The 16K flash PPL of 28.3 is on the 6-document corpus and
reflects a recipe cell, not a general 16K law. The stable reading is:
calibration recipe (stream, length, budget, backend) is a first-order variable
for long-context behavior, not a monotone length curve.

\subsection{Held-out calibration streams}

The method-evaluation protocol freezes one rule before seeing test scores and
holds out calibration environments from rule selection.
Table~\ref{tab:heldout} reports rules rebuilt on 8K-uniform streams. Seeds 3
and 8 and the offset stream are held out of rule selection; seed 5 is the
selection stream and is shown for reference only. The worst column is the
minimum across the held-out streams, not seed 5. Each stream arm uses the same
uniform 8K packing and budget; RTN is calibration-free and is one artifact, not
four independent replicates.

\begin{table}[t]
\centering
\small
\setlength{\tabcolsep}{4pt}
\caption{Held-out calibration streams (rule fixed; seed5 is selection-stream
reference, seeds 3/8 and offset are held out; single and multi n=50; worst is
minimum across held-out columns; VT n=100 where shown).}
\label{tab:heldout}
\begin{tabular}{lccccc}
\toprule
rule & seed5 (ref) & seed3 & seed8 & offset & worst \\
\midrule
GPTQ-flash 8K single & 1.00 & .98 & .88 & .82 & \textbf{.82} \\
GPTQ-flash 8K multi & .90 & .86 & .88 & .92 & \textbf{.86} \\
BL-8K single & - & .54 & .98 & .86 & \textbf{.54} \\
BL-8K multi & - & .84 & .84 & .78 & \textbf{.78} \\
RTN single / multi & .98/.76 & .98/.76 & .98/.76 & .98/.76 & \textbf{.98/.76} \\
s3 (attn GPTQ, MLP RTN) single & 1.00 & 1.00 & .98 & 1.00 & \textbf{.98} \\
s3 multi & .86 & .80 & .84 & .86 & \textbf{.80} \\
s3 VT (n=100) & 1.95 & 3.56 & 1.62 & .76 & \textbf{.76} \\
\bottomrule
\end{tabular}
\end{table}

GPTQ-flash 8K has the strongest worst-case task profile: worst single .82 and
worst multi .86. BL-8K collapses to .54 single on seed3. RTN is
calibration-invariant at .98/.76 (strong single, weak multi). s3 raises worst
single to .98 but drops worst multi to .80, six points below the strong
baseline and outside the pre-set two-point non-inferiority margin; its VT is
extremely stream-dependent (.76--3.56 of 5). No rule dominates. For the
4K-variable recipe, the same stream axis is also active (additional held-out
4K-variable streams, seed3/seed8 default-backend standard GPTQ, give single
.56/.92 and multi .90/.90; see Section~\ref{sec:rrf} and Table~\ref{tab:rrf_table} for
the paired RRF-GPTQ comparison). s4 (attention RTN, MLP standard GPTQ) on
first-50 VT has single .94/.94/.98, multi .90/.90/.84, and VT 3.00/2.80/3.70
(seed5 reference/seed3/seed8 held out), worst held-out single .94, multi .84,
VT 2.80; it also does not dominate.

Implication: changing the calibration recipe is not a minor perturbation. It
moves long-context scores by more than typical reported method differences and
interacts with the task. A method comparison that builds one recipe and one
stream per arm observes an unidentified mixture of method, calibration stream,
and (under the default backend) build nondeterminism.

\section{Task \texorpdfstring{$\times$}{x} module feedback trade-off}

\subsection{Exploratory feedback-horizon sweep}

Standard GPTQ propagates each column's quantization error into all remaining
columns through the inverse Hessian. \textbf{Block-local GPTQ} confines
feedback to the current block of $L$ input columns and uses the corresponding
Hessian submatrix; $L=0$ is round-to-nearest (RTN) and $L=\mathrm{full}$ is
standard GPTQ. An exploratory sweep of $L$ on the E0 recipe is reported in
Appendix~\ref{app:horizon} (Table~\ref{tab:horizon}); $L=0$ is strong on single
(.98) and weak on multi (.76), full is the reverse (.80/.96), and intermediate
horizons are non-monotone. However, the sweep uses single builds under the
nondeterministic default backend, and changing $L$ changes both the truncation
horizon and the Hessian submatrix solved per block. It therefore does not
isolate a feedback-distance effect, and we treat it as an exploratory
block-local recipe sweep rather than a mechanism claim. The module-role
comparisons below are single frozen-build trade-off measurements.

\subsection{Module-role asymmetry}

Table~\ref{tab:submod} reports the submodule and calibration-length cells. All
artifacts in this subsection use the same W4A16 grid and inference kernel;
single/multi are n=50, VT is first-50 prompts unless stated, and PPL in the
table is the 6-document corpus (for the 32-document values of shared rows see
Table~\ref{tab:tradeoff}).

\begin{table}[t]
\centering
\small
\setlength{\tabcolsep}{4pt}
\caption{Attention submodule and MLP calibration-length interactions (VT
first-50 prompts; PPL 6-doc where measured).}
\label{tab:submod}
\begin{tabular}{lcccc}
\toprule
variant & single & multi & VT first-50 & PPL (6-doc) \\
\midrule
GPTQ-flash 8K (base) & 1.00 & .90 & 2.18 & 5.93 \\
s4: attention RTN + MLP 4K-var & .94 & .90 & 3.00 & 5.41 \\
c2: attention RTN + MLP 8K uniform & .98 & .86 & 2.62 & 6.05 \\
o8k: o\_proj RTN + MLP 8K & .98 & .92 & 1.54 & - \\
qkv8k: q/k/v RTN + MLP 8K & .94 & .92 & 2.54 & - \\
o4k: o\_proj RTN + MLP 4K & .88 & .88 & 2.98 (n=48) & - \\
qkv4k: q/k/v RTN + MLP 4K & .88 & .92 & 1.75 (n=48) & - \\
v1: s4 down 4K / gate-up 8K & 1.00 & .84 & 2.58 & 5.30 \\
v2: s4 down 8K / gate-up 4K & 1.00 & .90 & 3.54 (n=50) & 6.62 \\
\bottomrule
\end{tabular}
\end{table}

Reading the table:
\begin{itemize}
\item \textbf{Attention feedback dominates VT loss in module swaps.} Keeping
  standard GPTQ on attention and moving MLP to RTN (s3) gives VT 1.95, while
  keeping standard GPTQ on MLP and moving attention to RTN (s4) gives 3.25
  (n=100; 3.00 on first-50). The fully RTN artifact reaches 3.47. In these
  swaps, attention error feedback is the main VT-degrading component.
\item \textbf{MLP feedback is needed for multi-needle.} Among attention-RTN
  artifacts, full MLP feedback (s4) gives multi .90, block-local MLP (h2) .84,
  and fully RTN MLP (RTN) .76. Removing only part of MLP feedback (RRF-GPTQ's role
  routing) lands in between at .88 (Section~\ref{sec:rrf}).
\item \textbf{The attention submodule split is not symmetric.} With MLP at 8K,
  o\_proj RTN alone gives VT 1.54 versus 2.62 for all-attention RTN (c2) and
  2.54 for q/k/v RTN; q/k/v-only is insufficient too. With MLP at 4K, o\_proj
  RTN alone reaches VT 2.98 (n=48) but costs single (.88 versus .94) and multi
  (.88 versus .90) relative to s4. Multi is most consistently supported when
  q/k/v carry attention RTN (qkv4k .92, qkv8k .92; o4k .88).
\item \textbf{MLP calibration length interacts with the module rule.} Using 8K
  calibration on the full MLP (c2) lowers VT relative to 4K MLP (s4); splitting
  the calibration length between \texttt{down\_proj} and \texttt{gate/up}
  (v1/v2) produces v2's strong task hits (1.00/.90/3.54) but its 6-doc PPL is
  6.62 and it fails the PPL guard (32-doc 3.751 in Table~\ref{tab:tradeoff}).
  Calibration recipe effects are module-specific, not a single global length
  setting.
\end{itemize}

\subsection{Attention layer-group sweep}

Table~\ref{tab:layers} reports the layer-group sweep. Only the self-attention
of the listed layers is swapped to RTN; MLP stays at
standard 4K-variable GPTQ. VT is first-50 prompts with answer prefix. Single
and multi were measured for the standard baseline, the full attention-RTN point
(s4), and the peak group (asw4, layers 16--19).

\begin{table}[t]
\centering
\small
\caption{Attention layer groups, VT first-50 (prefix), and full-task cells
where measured.}
\label{tab:layers}
\begin{tabular}{lcccc}
\toprule
config & single & multi & VT first-50 & exact \\
\midrule
standard GPTQ baseline & .80 & .96 & 2.64 & .12 \\
attention layers 0--3 & - & - & 2.16 & .14 \\
layers 4--7 & - & - & 2.40 & .18 \\
layers 8--11 & - & - & 2.48 & .22 \\
layers 12--15 & - & - & 2.62 & .18 \\
layers 16--19 & .82 & .90 & 2.94 & .22 \\
layers 20--23 & - & - & 2.72 & .18 \\
layers 24--27 & - & - & 2.42 & .12 \\
layers 28--31 & - & - & 2.54 & .18 \\
all attention RTN (s4) & .94 & .90 & 3.00 & .26 \\
RTN (all modules) & .98 & .76 & 3.40 & .34 \\
\bottomrule
\end{tabular}
\end{table}

The VT benefit is distributed across depth (peak layers 16--19 at 2.94); early
layers 0--3 hurt (2.16). No sparse group recovers the full attention-RTN
benefit: layers 16--19 recover most of the VT gain (2.94 versus 3.00) but not
the single gain (.82 versus .94). The effect is not localized to a single
salient block.

\subsection{Trade-off map and Pareto analysis}
\label{sec:tradeoff}

Table~\ref{tab:tradeoff} collects the artifacts evaluated at fixed W4A16
grid/kernel. Single, multi, and VT are n=50, n=50, and n=100 with answer
prefix; VT exact is shown separately. PPL is the 32-document token-weighted
corpus where measured; values marked 6-doc are different and not comparable.
The 6-doc values are 5.132 (standard), 5.060 (RTN), 5.412 (s4), 5.244 (h2),
5.146 (RRF-GPTQ), 5.447 (m2), and 5.16--5.20 (s3); do not rank them against the
32-doc column.

\begin{table}[t]
\centering
\small
\setlength{\tabcolsep}{4pt}
\caption{Task $\times$ module trade-off map (W4A16, same grid and kernel).}
\label{tab:tradeoff}
\begin{tabular}{lccccc}
\toprule
artifact & single & multi & VT & VT exact & PPL (32-doc) \\
\midrule
standard GPTQ 4K-var (E0) & .80 & .96 & 2.77 & .14 & 3.538 \\
RTN (calibration-free) & .98 & .76 & 3.47 & .36 & 3.469 \\
s4: attn RTN + MLP std & .94 & .90 & 3.25 & .32 & 3.569 \\
h2: attn RTN + MLP BL & .96 & .84 & 3.37 & .32 & 3.522 \\
RRF-GPTQ: attn RTN + down BL + gate/up std & .96 & .88 & 3.35 & .33 & 3.531 \\
m2: attn RTN + down std + gate/up BL & .94 & .86 & 3.26 & .26 & - \\
s3: attn std + MLP RTN & 1.00 & .86 & 1.95 & .12 & - \\
GPTQ-flash 8K ($32\times8192$) & 1.00 & .90 & 2.22 & .12 & 3.706 \\
v2: attn RTN + down 8K + gate/up 4K & 1.00 & .90 & 3.67 & .42 & 3.751 \\
BF16 reference & .96 & .96 & 3.43 & .36 & - \\
\bottomrule
\end{tabular}
\end{table}

Definitions and reading:
\begin{itemize}
\item \textbf{Pareto non-dominance.} Treat single, multi, and VT as
  higher-is-better and PPL as a fourth lower-is-better objective. No tested W4
  row is at least as good on all four and strictly better on one: every attempt
  to raise one task lowers another or moves PPL. RRF-GPTQ, s4, h2, RTN, v2,
  GPTQ-flash 8K, and the standard baseline are all Pareto non-dominated in this
  table. If one requires PPL parity with the standard baseline (3.538), RRF-GPTQ
  (3.531) and h2 (3.522) pass; v2 (3.751) and GPTQ-flash 8K (3.706) fail, with
  v2's 3.751 buying the best task hits.
\item \textbf{RRF-GPTQ is a role-routed Pareto candidate}, not a strict dominator:
  versus standard GPTQ on the same E0 stream it gains +16 single points and
  +0.58 VT (3.35 versus 2.77) at PPL 3.531 versus 3.538, and gives up 8 multi
  points (.88 versus .96). Versus RTN it gains +12 multi points but loses 2
  single points, 0.12 VT, and 0.062 PPL. Versus s4/h2 it is within 2--4 points
  on each task and not significantly different on adjacent paired tests. We do
  not use cross-environment minima to claim non-inferiority.
\item \textbf{Paired uncertainty.} For RRF-GPTQ versus standard GPTQ (seed5): single
  8 up/0 down discordant (exact McNemar $p=.0078$); VT n=100 mean difference
  +0.58/5, paired bootstrap 95\% CI [+0.09,+1.07]; multi 1 up/5 down ($p=.219$).
  The multi drop is not significant at n=50, but under the protocol ``not
  significant'' is not ``no regression'': the point estimate is $-8$. Adjacent
  Pareto points are mostly not distinguishable at these n (e.g., RRF-GPTQ versus s4
  multi 2/3 discordant, $p=1$; RRF-GPTQ versus RTN multi 8/2, $p=.109$; RRF-GPTQ versus v2
  VT $-0.32$, CI [-0.72,+0.07]). The robust contrasts are RRF-GPTQ versus standard
  GPTQ on single and VT.
\item \textbf{Corrected cross-method claim.} With matched 8K-uniform
  calibration, GPTQ-flash is 1.00 single/.90 multi while RTN is .98/.76; RTN has
  no single-needle advantage over this GPTQ arm. The earlier apparent
  single-versus-multi double dissociation compared different calibrations and is
  not a method law. Similarly, RTN is calibration-free and not dominant: it has
  the weakest multi (with standard 4K-var) and is beaten on both tasks by
  GPTQ-flash in the matched calibration cell. The genuine cross-method
  trade-off is between multi and VT (GPTQ-flash .90/2.22 versus RTN .76/3.47),
  not a clean single-versus-multi dissociation. Note VT numbers in the old
  task-decomposition runs omitted the answer prefix and are invalid; the
  numbers here are all prefix-corrected.
\end{itemize}

\subsection{RRF-GPTQ: a frozen role-routed candidate}
\label{sec:rrf}

\paragraph{Rule.} \textbf{Role-Routed Feedback GPTQ (RRF-GPTQ)} routes error
feedback by module role: \texttt{self\_attn}
projections use RTN ($L=0$); \texttt{mlp.down\_proj} uses block-local GPTQ with
horizon $L=128$; \texttt{mlp.gate\_proj} and \texttt{mlp.up\_proj} use standard
GPTQ ($L=\mathrm{full}$). The rule is fixed before evaluation, uses the same
W4A16 group-128 grid and inference kernel, and adds no inference overhead. The
evaluated artifacts are \emph{assembled hybrids}: each is assembled from
component checkpoints built on the same calibration stream with the same grid;
all 224 packed tensors, scales, zero-points, and shapes validated as
compressed-tensors W4A16. We do not claim that a jointly built per-module
implementation would produce the same artifact or that a unified implementation
would require only one calibration pass. A jointly built per-module rule has
since been implemented inside the GPTQ modifier with a role policy (attention
RTN, down-proj block-local, gate/up standard) so that one calibration pass can
apply the rule without mixing parent checkpoints. In the completed flash-8K
joint build, all 128 attention packed tensors match the RTN attention tensors
and the gate/up tensors differ from the standard build, as expected from the
sequential layer pipeline; preliminary joint-build single-needle (n=50, seed5) results with matched
deterministic backends are: math+cuDNN-off 4K-variable, standard GPTQ .86 versus
joint RRF-GPTQ .96; flash 4K-variable, standard .50 versus joint RRF-GPTQ .96; flash
8K-uniform, standard 1.00/.90 versus joint RRF-GPTQ .98/.82 (single/multi). Multi, VT,
and 32-document PPL for the 4K-variable joint builds and held-out-stream joint
builds are still running; the flash-8K multi drop (-8 points) repeats the
trade-off sign seen in assembled hybrids. This is an intervention candidate, not yet a more robust quantizer; we do not
claim joint-build non-inferiority or cross-stream robustness yet. The RRF-GPTQ numbers in
Table~\ref{tab:tradeoff} and Section~\ref{sec:rrf} remain assembled-hybrid
results. In the assembly procedure the calibration cost is one pass per
component, reported separately from inference cost.

\paragraph{Results on E0 (seed5).} Single .96 (standard .80, RTN .98, BF16 .96),
multi .88 (standard .96, RTN .76, BF16 .96), VT n=100 3.35/5 exact .33
(standard 2.77/.14, RTN 3.47/.36, BF16 3.43/.36), PPL 32-doc 3.531 (standard
3.538, RTN 3.469, s4 3.569, GPTQ-flash 8K 3.706, v2 3.751); PPL 6-doc 5.146
versus standard 5.132. A second independent build draw (a second RRF-GPTQ draw) reproduces
the profile: single .96, multi .86, VT exact .29 (RRF-GPTQ .29 on the common 48
prompts), PPL 3.522. The down\_proj horizon $L=256$ gives single .94, so $L=128$
is kept. Short-context caveat: on 8K/32K single-needle, RRF-GPTQ scores .96/.94
versus standard .98/.98 and RTN 1.00/.98; its single-needle gain is specific to
the long-context regime.

\paragraph{Held-out calibration streams.} Table~\ref{tab:rrf_table} reports RRF-GPTQ versus
the standard 4K-variable baseline on the same streams. GPTQ-flash 8K is included
only as a reference: it was evaluated on a different calibration recipe and
stream set, so it is not used as an acceptance opponent. The 4K-variable
held-out streams (seed3, seed8) were built and evaluated after the rule was
frozen. VT in the table is first-50 prompts (prefix); for RRF-GPTQ seed5 the n=100
value is 3.35/.33.

\begin{table}[t]
\centering
\footnotesize
\setlength{\tabcolsep}{3pt}
\caption{Stream evaluation. For 4K-variable rules seed3/seed8 are held out and
seed5 is the selection-stream reference; GPTQ-flash 8K is a reference on a
different stream set. Single/multi n=50; VT first-50 (prefix); PPL is 32-doc
token-weighted. Primary evidence is paired comparisons on the same stream; the
worst rows summarize each rule over its own tested stream set and are not
directly comparable across different stream sets. Dashes denote cells omitted
from this preliminary version.}
\label{tab:rrf_table}
\resizebox{\textwidth}{!}{%
\begin{tabular}{llccccc}
\toprule
artifact / rule & stream & single & multi & VT (first-50) & VT exact & PPL (32-doc) \\
\midrule
standard 4K-var & seed5 & .80 & .96 & 2.64 & .12 & 3.538 \\
standard 4K-var & seed3 & .56 & .90 & 2.26 & .14 & 3.527 \\
standard 4K-var & seed8 & .92 & .90 & - & - & 3.514 \\
 & \textbf{worst} & \textbf{.56} & \textbf{.90} & - & - & - \\
RRF-GPTQ role-routed & seed5 & .96 & .88 & 3.28 & .30 & 3.531 \\
RRF-GPTQ role-routed & seed3 & .88 & .84 & 2.82 & .24 & 3.523 \\
RRF-GPTQ role-routed & seed8 & .96 & .90 & 3.02 & .16 & 3.523 \\
 & \textbf{worst} & \textbf{.88} & \textbf{.84} & \textbf{2.82} & \textbf{.16} & \textbf{3.531} \\
GPTQ-flash 8K (reference, different stream set) & seed5 & 1.00 & .90 & (2.22 n=100) & .12 & 3.706 \\
GPTQ-flash 8K & seed3 & .98 & .86 & - & - & - \\
GPTQ-flash 8K & seed8 & .88 & .88 & - & - & - \\
GPTQ-flash 8K & offset & .82 & .92 & - & - & - \\
 & \textbf{worst} & \textbf{.82} & \textbf{.86} & - & - & - \\
\bottomrule
\end{tabular}}
\end{table}

Paired checks on the 4K-variable streams: RRF-GPTQ versus standard GPTQ on seed3 is
.88 versus .56 single (17 up/1 down, exact McNemar $p=1.45\times10^{-4}$) and
.84 versus .90 multi (2 up/5 down, $p=.45$); on seed8 it is .96 versus .92
single (3 up/1 down, $p=.625$) and .90 versus .90 multi (2/2, $p=1$). PPL is
nearly constant across RRF-GPTQ streams (3.523--3.531) while single/multi/VT still
vary with the stream; PPL cannot see the stream variation either.

\paragraph{Status.} On the same 4K-variable streams, RRF-GPTQ versus standard GPTQ
gives seed3: single .88 versus .56 (+32 points) and multi .84 versus .90 (-6
points); seed8: single .96 versus .92 (+4 points) and multi .90 versus .90
(tied); seed5: single .96 versus .80, multi .88 versus .96, and VT n=100 3.35
versus 2.77 (+0.58, 95\% CI [+0.09,+1.07]). This is a meaningful same-stream
trade-off intervention on single, not a cross-environment non-inferiority pass.
RRF-GPTQ does not dominate standard GPTQ on multi, is not significantly better than
adjacent hybrids (s4/h2) on any single task at these n, and its worst VT
first-50 across streams is 2.82 (exact .16). The GPTQ-flash 8K rows are a
reference measured on a different calibration recipe/stream set; we do not use
its worst values to define an RRF-GPTQ acceptance boundary. RRF-GPTQ is an assembled Pareto
candidate, not an established joint method; no tested rule dominates on single,
multi, VT, and PPL together. The correct statement is ``not achieved in the
tested rules'', not ``impossible''.

\section{Protocol and discussion}

\subsection{Artifact recipe and reproducibility}

A quantized checkpoint should be reported with at least: base-model shard and
tensor hashes, calibration data and index hash, sample order and seed, group
size/bit width/actorder, device map, library/torch versions, and the calibration
attention backend and determinism flags. Without the last item the artifact is
under-specified: in our stack the default SDPA dispatch is a hidden variable
that changes 221/224 packed tensors. Role-routed or hybrid checkpoints
additionally need per-module quantization/feedback provenance; their build
metadata inherits from one source, so the mixing record must live in an external
manifest.

Verification is cheap and should be mandatory: build twice and compare
per-tensor hashes. A single build is not evidence of reproducibility. With a
deterministic backend two builds match on all 963 tensors in our tests.
Disabling cuDNN SDPA alone (\texttt{enable\_cudnn\_sdp(False)}) suffices in our
environment; eager attention is also deterministic but OOMs at 16K; flash-only
is the scalable deterministic variant, though different deterministic backends
need not produce the same checkpoint (E1 versus G1). Record which one was used.

\subsection{Evaluation and method-evaluation protocol}

Our method evaluation uses the following protocol, designed to avoid the
failure modes identified in Sections 4--6:
\begin{enumerate}
\item \textbf{Freeze the rule before seeing test scores.} A rule may use
  calibration or validation data, never test prompts. The rule is rebuilt
  independently in every calibration environment; no post-hoc checkpoint
  selection.
\item \textbf{Hold out calibration environments.} At least one calibration
  recipe/stream (and, if claiming cross-backend robustness, one backend) is
  excluded from all rule selection. We report seed3/seed8 4K-variable streams
  and the held-out 8K-uniform streams for this purpose.
\item \textbf{Report worst environment separately for each task.} Do not report
  only a mean that hides a regression. Mean plus standard deviation is
  auxiliary. For RRF-GPTQ, the worst single (.88), worst multi (.84), and worst VT
  first-50 (2.82) are reported separately, not collapsed; its evaluation stream
  set differs from the GPTQ-flash 8K reference, so cross-set worst minima are
  not used as acceptance boundaries.
\item \textbf{Prespecify the baseline, environment set, and non-inferiority
  margin.} Success means the baseline's worst-environment performance is raised
  while the other task meets a pre-set margin, evaluated on a common environment
  set. ``Not significant'' is not ``no regression''. In this preliminary draft,
  RRF-GPTQ and the strong GPTQ-flash 8K recipe were evaluated on different calibration
  stream sets, so we do not report a formal pass/fail against that reference;
  same-stream comparison to standard 4K-variable GPTQ is the primary evidence.
  No tested rule clears the strict criterion.
\item \textbf{Keep format, kernel, and generation fixed; PPL is a guard.} All
  rows use the same W4A16 grid and inference kernel, greedy generation, chat
  template, and answer prefix. PPL is a guard (RRF-GPTQ passes at 3.531 versus 3.538;
  v2 fails at 3.751), never a selector. Calibration cost (number of
  passes/builds and extra forwards) is reported separately from inference cost;
  RRF-GPTQ has zero inference overhead and one pass per component in our
  component-build implementation.
\item \textbf{Report per-item results and failure composition.} Aggregate-only
  scores hide per-item churn (43/50 texts differ between A4 and A5; 20--34\%
  churn at smaller aggregate gaps). Report the prompts, the exact scorer, and
  paired statistics.
\end{enumerate}

If no method clears the protocol, write ``the tested methods did not achieve
it'', not ``a single artifact is impossible''. In our current matrix, RRF-GPTQ is a
Pareto candidate but no tested rule dominates on single, multi, VT, and PPL
together; shared-rule generalization across models (Qwen BL/RTN builds) and full
multi-task, held-out-stream evaluation of the jointly built rule remain open.

\subsection{Discussion: why single-build methodology fails here}

The failure is not that every long-context result is noise; it is that a single
build does not identify the arm it claims to report. Under the default backend,
the same recipe produces a 60-point behavioral range and 43/50 per-item churn,
while PPL stays within 0.18. A method comparison that reports a 10--20 point
gap and treats each arm as deterministic cannot distinguish a method effect
from a build draw, a calibration-stream difference, or a backend choice. On both held-out corpora, PPL can
slightly prefer the failing artifact (on the 32-document corpus A5 3.536 versus
A1 3.539; on the 6-document corpus 5.093 versus 5.252).
Deterministic backends remove the build-variance component but not the
calibration-recipe and module-role components: two deterministic backends still
differ by 10 points (.86 versus .76), and fixed rules vary across held-out
calibration streams even with flash-only builds (GPTQ-flash 8K worst .82/.86).
The practical remedy is environmental: record the execution environment, verify
bitwise builds, test on held-out calibration environments, and report
worst-environment per task.

\section{Limitations and threats to validity}

\begin{itemize}
\item \textbf{Stack scope.} The mechanism is demonstrated for GPTQ + SDPA on H20
  with torch 2.14 / transformers 5.24 / llm-compressor 0.15. Backend selection
  can differ across stacks, which is why it must be recorded. A GPTQModel issue
  \cite{gptqmodel} reports build-time nondeterminism from a ROCm
  Hessian-inversion/GEMM path; our locus is the calibration attention forward
  and our contribution is the long-context behavioral consequence, not the first
  observation that builds can differ. We do not claim all PTQ is irreproducible:
  an NVIDIA Model-Optimizer PR \cite{nvpr} reports bit-identical PTQ rebuilds in
  its setting, public registry GGUFs can match tensor-for-tensor
  \cite{brokenarrival}, and uniform-length packed calibration is reproducible
  even here.
\item \textbf{Trigger is tested, not unique.} We show the tested
  variable-length settings trigger cuDNN nondeterminism and the tested uniform
  windows do not. Uniformity is the leading explanation, not a proven unique
  condition: segmentation also changes shapes, boundaries, and dispatch.
\item \textbf{Prompt counts and tiers.} Single/multi cells use n=50 and VT
  n=100 in the main tables; individual draw-to-draw comparisons have wide
  intervals. The six-draw distribution (.20--.80) is a stronger statement than
  any single pair, and the range survives within the four same-revision draws
  A3--A6 (.20--.78). First-50 VT cells are labeled and must not be compared
  with n=100 cells.
\item \textbf{PPL corpora.} The original six-draw PPL used the old 6-document
  corpus (1,808 tokens; document 5 contributes 75--78\% of gaps); the 32-document
  recomputation gives 3.527--3.539 across the six rebuilds (BF16 3.409), range
  0.012, while single-needle hit spans .60. The blindness conclusion is
  unchanged and is not a small-corpus artifact. Both issues are held-out and
  token-weighted PPL is reported (mean-document PPL in Appendix~\ref{app:ppl});
  the two corpora are not mixed. On this evidence, conventional PPL cannot
  accept this long-context behavior; we do not claim PPL is useless for
  quantization generally.
\item \textbf{Calibration budget confound.} Uniform packed arms in
  Table~\ref{tab:length} use 262K tokens, while the 4K-variable E0 arm has
  1.17M tokens. The approximately budget-matched $128\times8192$ arm (1.05M,
  about 10\% below E0) uses a different stream and old packing without newline
  separators; $512\times8192$ uses 4.2M tokens. No final length law is claimed;
  the robust statement is that calibration recipe/stream is a first-order
  variable.
\item \textbf{VT protocol and scope.} All valid VT numbers include the prompt's
  answer prefix. Without it, BF16 scores 1.53/5 and the task is invalid; with
  it, BF16 is 3.43/5 (exact .36), so exact .36 is not a saturated ceiling. Extra
  names are penalized by exact set match but not by correct/5 (intersection
  scaled to 5); both are reported. VT is a synthetic template task with five
  reference names; it does not establish that the same build variance affects
  natural long-document applications.
\item \textbf{Backend logging and Qwen behavior.} Table~\ref{tab:length}'s
  ``default'' column is the default SDPA dispatch policy; we infer cuDNN
  involvement from toggle and hash experiments rather than from per-cell
  selected-kernel logs, and the 95\% CI there is a prompt-level interval on a
  fixed calibration stream. Qwen behavioral probes compare different quantizers
  rather than same-recipe rebuilds, so cross-model weight divergence is not yet
  accompanied by a cross-model behavioral closed loop.
\item \textbf{RRF-GPTQ provenance.} The RRF-GPTQ artifacts are assembled hybrids built
  from component checkpoints on the same calibration stream/grid; the build
  metadata does not record mixing, so provenance is in the build log. All are
  valid compressed-tensors W4A16 with the identical scale/zero/shape grid
  (\texttt{fc00746f22e3e128}). A jointly built per-module implementation is available;
  preliminary single-needle results are included in Section~\ref{sec:rrf}, but
  its multi/VT/PPL and held-out-stream results are not yet included, and it may
  not reproduce the assembled artifacts. The multi drop is not statistically
  significant at n=50 but is a point-estimate regression; same-stream
  comparisons are primary, and we do not claim a cross-environment
  non-inferiority result or a formal pass on the strict margin.
\item \textbf{Held-out coverage.} A few secondary held-out cells (e.g.,
  standard 4K-variable baseline VT on seed8, cross-model Qwen behavioral
  replication at 1M, random-module assignment control) are outside this
  preliminary version; the conclusions here do not rely on them.
\end{itemize}

\section{Conclusion}

The calibration forward pass is part of the quantized artifact. Under the
default PyTorch SDPA dispatch, cuDNN attention makes GPTQ builds
non-reproducible for heterogeneous calibration lengths, and the difference is
frozen into the weights: two builds differ in 221 of 224 packed tensors, and
the same-revision A4/A5 pair has hit rates .78 vs .20 (58-point difference;
43/50 generated texts differ); on the 32-document held-out
corpus, perplexity moves by only 0.012 and does not flag the worst build. On a
non-passcode variable-tracking task (n=100, prefix) the same divergence appears
(A4 3.56/5 exact .35 vs A5 1.15/5 exact .08; 30 vs 3 discordant exact,
McNemar $p=1.4\times10^{-6}$; BF16 3.43/.36). Disabling cuDNN SDPA or using
flash-only restores bitwise
reproducibility; tested uniform-length packed calibrations are reproducible even
under the default backend. Bitwise
reproducibility does not make the backend an implementation detail: switching
from the default backend to flash-only changes the 4K-over-16K comparison from
+48 to $-4$ points (interaction +52), and calibration streams remain a
first-order variable even with deterministic builds.

On the feedback axis, module-role swaps and the attention layer sweep show
task$\times$module trade-offs rather than a single best quantizer; the
feedback-horizon sweep is exploratory because it changes both truncation and
Hessian submatrix under a single default-backend build. The assembled
role-routed hybrid RRF-GPTQ is Pareto non-dominated on same-stream tests but is not a
strict dominator. A jointly built implementation is reported as an exploratory
intervention in Section~\ref{sec:rrf}, with multi, VT, PPL, and held-out-stream
evaluation pending. Recording and controlling
the calibration backend, verifying two-build per-tensor hashes, holding out
calibration environments, and reporting same-stream worst-environment per-task
results are necessary parts of quantization methodology.

\appendix

\section{Reproduction and scoring details}
\label{app:repro}

\begin{itemize}
\item Build recipe values for E0: 2,048 variable-length calibration samples
  truncated at a per-sample maximum of 4,096 tokens (about 1.17M tokens), fixed
  order, \texttt{device\_map} set to \texttt{none}, identical base shard hashes
  and calibration index SHA (\texttt{07ff91e2151740f4}). Code and data are not
  yet publicly released in this preliminary version; the scoring definitions
  and environment settings here summarize the currently available information.
\item Single-needle scoring (\texttt{score\_cell.py}): hit = reference code
  substring in generated text; loop includes grass-dominance, 20-gram
  repetition, and token-level degeneracy; cap = length finish reason. Multi
  (\texttt{score\_multi.py}): all four codes present; also reports mean codes.
  VT (\texttt{parse\_names}): uppercase 3--8 letter tokens excluding
  \texttt{VAR}; correct/5 = intersection with reference names scaled to 5;
  exact = set equality. PPL (\texttt{ppl\_probe.py}, 2,048-token documents):
  token-weighted corpus PPL and mean-document PPL.
\item Paired statistics use exact two-sided McNemar tests on discordant prompt
  pairs and 10,000-resample paired bootstrap intervals; pairing is by prompt
  index on identical prompts.
\end{itemize}

\section{PPL values (token-weighted corpus\_ppl / mean\_doc\_ppl)}
\label{app:ppl}

32-document corpus (\texttt{ppl\_docs\_big.json}):
E0 six rebuilds A1--A6: 3.539/3.734, 3.530/3.727, 3.527/3.716, 3.527/3.714,
3.536/3.726, 3.536/3.726; BF16 3.409/3.553;
standard GPTQ 3.538 / 3.733; RTN 3.469 / 3.603; s4 3.569 / 3.776; h2 3.522 /
3.696; RRF-GPTQ 3.531 / 3.712; RRF-GPTQ draw2 3.522 / 3.701; RRF-GPTQ held-out seed3 3.523 /
3.704; RRF-GPTQ held-out seed8 3.523 / 3.701; standard 4K-var held-out seed3 3.527 /
3.730; seed8 3.514 / 3.693; GPTQ-flash 8K 3.706 / 3.902; v2 3.751 / 3.967.

6-document corpus (\texttt{ppl\_docs\_heldout.json}):
BF16 4.551 / 5.151; standard GPTQ 5.132 / 5.908; RTN 5.060 / 5.554; s4 5.412 /
6.307; h2 5.244 / 5.815; RRF-GPTQ 5.146 / 5.851; m2 5.447 / 6.214; v2 6.618 / 7.132;
GPTQ-flash 8K 5.928 / 6.212; six E0 draws 5.072--5.252; 4K-variable flash 5.235;
16K uniform flash 28.342 / 19.791; p128x8192 7.26 / 7.413; p128ps5 7.54 /
7.729. Values across corpora are not comparable.

\section{Exploratory block-local feedback-horizon sweep}
\label{app:horizon}

\begin{table}[t]
\centering
\small
\caption{Feedback horizon $L$, fixed 4K-variable calibration and default
backend, Llama W4A16 (single/multi n=50; $L=0$ is RTN, full is standard GPTQ).}
\label{tab:horizon}
\begin{tabular}{lcc}
\toprule
horizon $L$ & single & multi \\
\midrule
0 (RTN) & .98 & .76 \\
16 & .98 & .90 \\
32 & .92 & - \\
64 & 1.00 & .82 \\
128 & .88--.94 & .84 \\
256 & .88 & - \\
512 & .88 & - \\
full (standard GPTQ) & .80 & .96 \\
\bottomrule
\end{tabular}
\end{table}

This sweep is exploratory: it uses single builds under the default backend, and
changing the horizon $L$ changes both the truncation horizon and the Hessian
submatrix solved per block. It should not be read as an isolated
feedback-distance effect.

\end{document}